\documentclass{article}
\usepackage[T1]{fontenc}
\usepackage[table]{xcolor}
\usepackage[export]{adjustbox}

\usepackage{microtype}
\usepackage{booktabs}      
\usepackage{graphicx}      
\usepackage{pifont}     
\usepackage{booktabs} 
\usepackage{tabularx}
\usepackage[most]{tcolorbox}
\tcbuselibrary{listings,breakable}
\definecolor{usercolor}{RGB}{220,240,255}
\definecolor{llmcolor}{RGB}{230,255,230}

\tcbuselibrary{listings,breakable}

\newtcolorbox{userbox}[1][]{
  enhanced,
  breakable,
  listing only,           
  colback=usercolor,
  colframe=blue!50!black,
  boxrule=0.8pt,
  arc=3pt,
  left=3pt, right=3pt, top=2pt, bottom=2pt,
  title=#1,
}

\newtcolorbox{llmbox}[1][]{
  enhanced,
  breakable,
  listing only,
  colback=llmcolor,
  colframe=green!60!black,
  boxrule=0.8pt, arc=3pt,
  left=3pt, right=3pt, top=2pt, bottom=2pt,
  title=#1
}

\usepackage{hyperref}
\usepackage{xurl}

\usepackage{multicol}
\usepackage{multirow}

\usepackage[preprint]{icml2026}
\usepackage{balance}
\usepackage{amsmath}
\usepackage{amssymb}
\usepackage{mathtools}
\usepackage{amsthm}

\usepackage{graphicx}
\usepackage{subcaption}
\usepackage[capitalize,noabbrev]{cleveref}
\usepackage{capt-of} 
\theoremstyle{plain}

\theoremstyle{definition}

\theoremstyle{remark}

\usepackage[textsize=tiny]{todonotes}

\icmltitlerunning{VE-Coder: Harnessing Coding Agents for Video Editing}

\begin{document}
\raggedbottom
\twocolumn[{
\icmltitle{VE-Coder: Harnessing Coding Agents for Video Editing}


\icmlsetsymbol{equal}{*}

\begin{icmlauthorlist}
\icmlauthor{Zhaoxi Zhang}{pku,equal}
\icmlauthor{Jiangtao Wu}{pku,equal}
\icmlauthor{Wenhan Yu}{buaa,equal}
\icmlauthor{Hao Liang}{pku}
\icmlauthor{Zishan Shu}{pku}
\icmlauthor{Jiahui Liang}{indi}
\icmlauthor{Weikang Li}{pku}
\icmlauthor{Yunfang Wu}{pku}
\end{icmlauthorlist}
\icmlaffiliation{pku}{Peking University}
\icmlaffiliation{buaa}{Beihang University}
\icmlaffiliation{indi}{Independent Researcher}

\icmlcorrespondingauthor{Weikang Li}{wavejkd@pku.edu.cn}
\icmlcorrespondingauthor{Yunfang Wu}{wuyf@\allowbreak pku.\allowbreak edu.\allowbreak cn}

\icmlkeywords{Machine Learning, ICML}

\vskip 0.3in
\begin{minipage}{\textwidth}
    \centering
    \includegraphics[width=\textwidth]{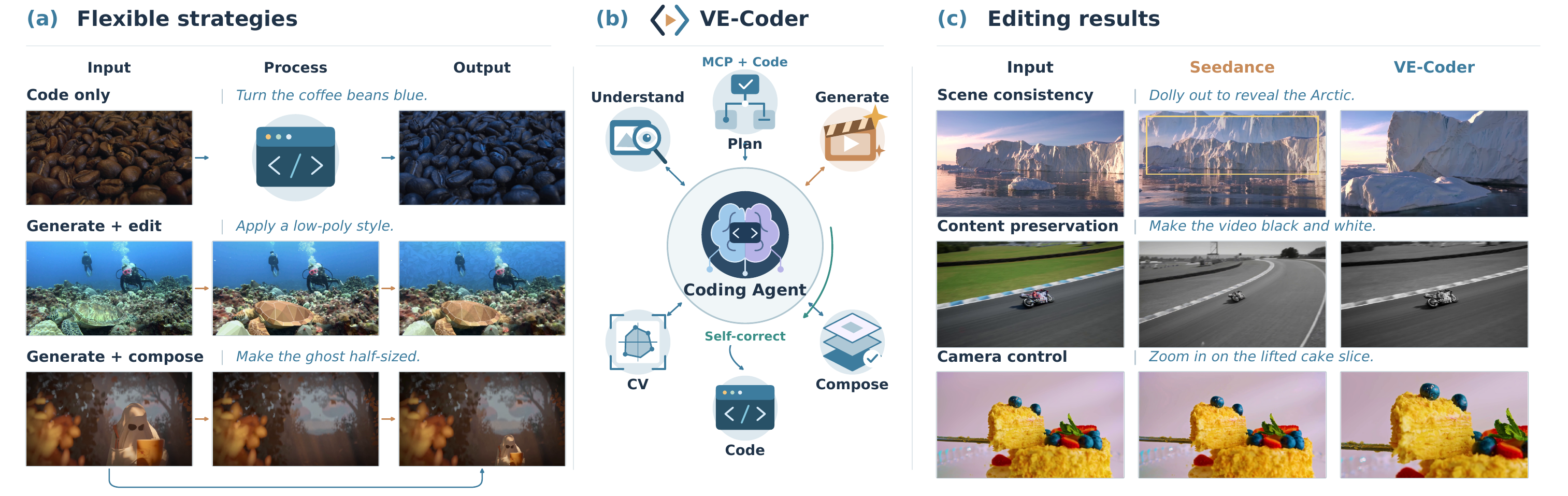}
    \captionof{figure}{\textbf{VE-Coder brings coding agents to instruction-driven video editing.}
    (a) Editing strategies include code-only editing, generation followed by editing, and generation with source-footage compositing.
    (b) A coding agent coordinates understanding, planning, generation, and programmatic editing through MCP tools and native code, inspecting intermediate results to refine its actions.
    (c) Comparisons with direct Seedance invocation illustrate scene consistency during camera pullback, content preservation under black-and-white conversion, and targeted zoom.}
    \label{fig:spatialscout-teaser}
\end{minipage}
\vskip 0.15in
}]



\printAffiliationsAndNotice{*Equal Contribution}

\begin{abstract}
Instruction-driven video editing requires models to make requested changes while preserving relevant source content and temporal consistency. We introduce \textbf{VE-Coder}, a \textbf{v}ideo-\textbf{e}diting harness that places a general-purpose \textbf{coding agent} at the center of an adaptive workflow combining video-generation models with task-specific programs. VE-Coder integrates three capabilities: grounded edit execution, which uses source-video observations to guide generation and code; persistent editing state, which tracks asset histories, generation jobs, and searchable task context; and complementary output assessment, which combines visual inspection with checks of delivery requirements and content preservation, including segments shifted along the timeline. The agent can interleave these capabilities to select and revise editing strategies without following a fixed tool sequence. Experiments on CoVEBench and IVEBench, using two Seedance backends and two coding agents, show that VE-Coder improves average editing scores over direct model invocation. With Codex, it raises the average scores by 11.25–16.33 points across the two benchmarks and backends. Component ablations favor the full configuration, while behavioral analyses show how the agent combines prompt refinement, generation, code-based editing, compositing, and review. VE-Coder demonstrates that coding agent can play a central role in video editing, inspiring more agentic methods in this field.
\end{abstract}
    
\section{Introduction}

Instruction-driven video editing enables users to modify existing videos through natural-language instructions and visual references.
In real-world scenarios, editing instructions often depend on the source content and combine multiple changes with implicit requirements for timing, visual consistency, and content preservation.
Recent generative models offer increasingly powerful content editing capabilities~\cite{minimaxh3,seedance25,klingo3pro}, and editing agents coordinate these capabilities with other tools through planning, execution, and refinement~\cite{chen2026auto,yu2026aurora}.

However, existing generative models remain limited in their ability to jointly satisfy multiple editing requirements~\cite{wu2026covebench,ICLR2026_ddfe6bae}. More fundamentally, despite their strong capabilities in visual content generation, generative models generally lack the sophisticated intent understanding and reasoning abilities of large language models. In contrast, LLM-based agents can understand complex instructions, reason about editing strategies, perceive intermediate results, and take actions through tools, but cannot directly produce fine-grained visual content. Combining these complementary capabilities offers a promising direction for addressing the diverse and interdependent requirements of video editing: LLM-based agents handle high-level understanding, reasoning, and decision-making, while generative models provide specialized visual generation and transformation capabilities.

Realizing this combination requires an agent that can flexibly coordinate generative models and other processing tools according to task-specific requirements. We therefore propose placing a coding agent at the center of the video editing workflow. Unlike agents restricted to predefined operations~\cite{wang2024executable}, coding agents can implement task-specific processing as executable programs, compose heterogeneous tools, and iteratively refine their solutions based on execution feedback. To support this workflow, a dedicated video editing harness is needed to provide source-video observations, manage intermediate assets and editing states, and enable systematic inspection and assessment of rendered results.

Building such a harness presents three challenges:
(i) editing instructions can express implicit goals that require reasoning over the source video~\cite{zhou2026thinkv2v}, leaving the agent to determine which generative and programmatic operations can realize them;
(ii) successive edits change the content and temporal relationships on which later operations depend~\cite{zeng2026cassette}, so intermediate results can invalidate assumptions underlying subsequent steps;
and (iii) successful execution does not establish editing correctness, as instruction compliance, and source preservation must be assessed together~\cite{wu2026covebench}.

In this paper, we propose \textbf{VE-Coder}, the first video editing harness built around a general-purpose coding agent.
VE-Coder provides:
(i) \textbf{Grounded Edit Execution}, which combines user instructions with source-frame observations to interpret editing requirements and implement them through generation and code;
(ii) \textbf{Persistent Editing State}, which stores searchable task context, asset histories, and execution records to support subsequent decisions;
and (iii) \textbf{Complementary Output Assessment}, which combines visual inspection, specification checks, and frame comparisons to assess edits and content preservation, including explicitly matched segments shifted along the timeline.
The agent interleaves these capabilities to revise its decisions and code without a prescribed tool sequence.

Experiments on CoVEBench and IVEBench show that VE-Coder improves overall editing performance with Seedance 2.0 Fast~\cite{seedance20fast} and Seedance 2.5~\cite{seedance25}.
With Codex as the coding agent, VE-Coder achieves average scores of 66.41 and 67.76 on CoVEBench, exceeding direct invocation of the respective backends by 16.33 and 15.17 points.
On IVEBench, the corresponding scores are 72.15 and 72.72, with gains of 14.74 and 11.25 points. We apply multiple evaluation metrics, including LLM-based rubrics, and reward models.

Our contributions are threefold:
\begin{itemize}
    \item We introduce VE-Coder, the first video editing harness that combines coding agents with generative tools.
    \item We integrate grounded execution, persistent editing state, and complementary output assessment to support iterative refinement.
    \item Experiments on CoVEBench and IVEBench demonstrate overall score gains across two Seedance backends and two coding agents, supported by component ablations and analyses of editing behavior and tool use.
\end{itemize}

\section{Methodology}
\label{sec:method}

\begin{figure*}[t]
    \centering
    \includegraphics[width=\textwidth]{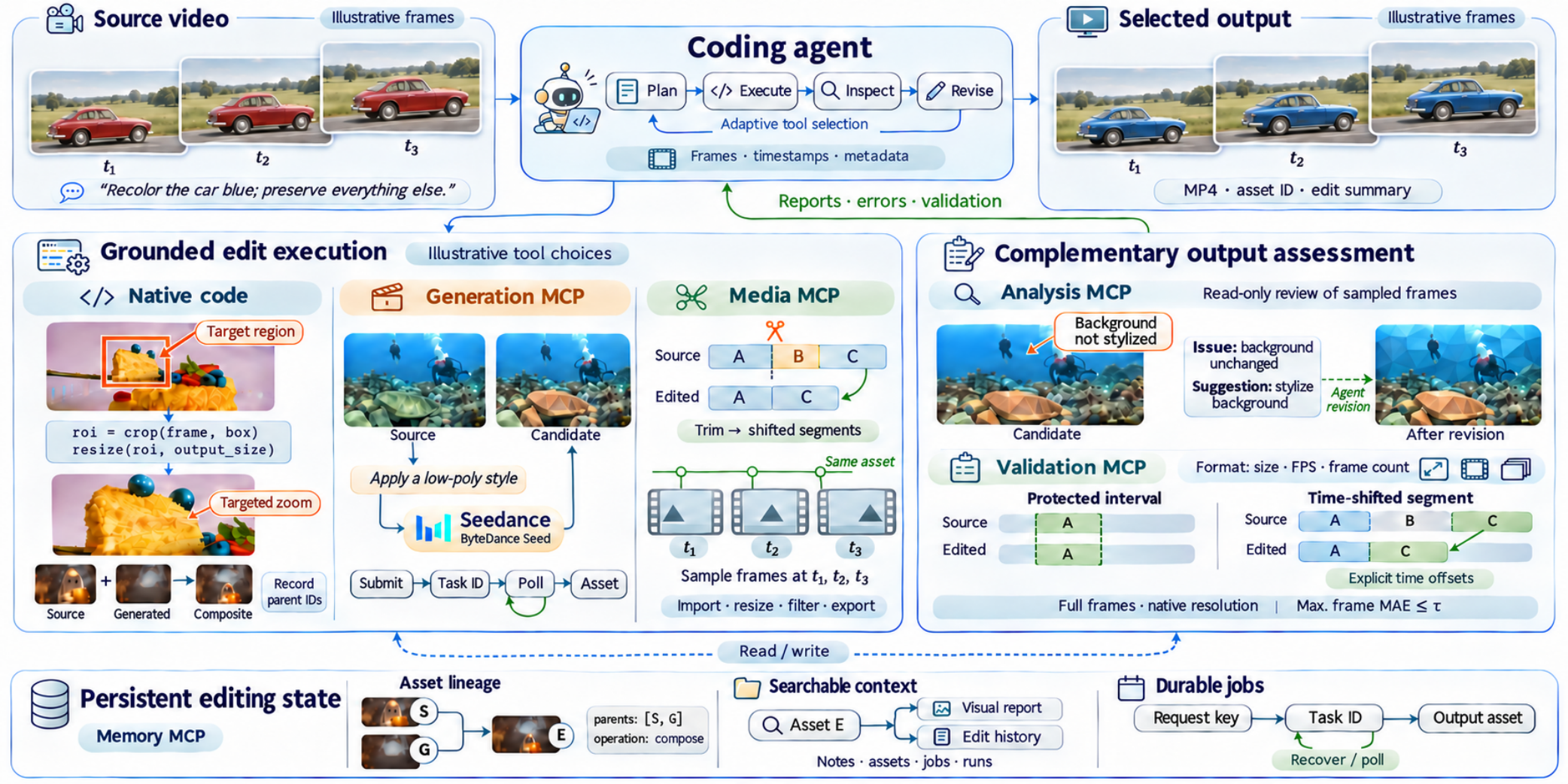}
    \caption{\textbf{Architecture and editing workflow of VE-Coder.}
    A coding agent iteratively edits videos using native code and MCP tools for generation, media processing, analysis, and validation.
    Visual feedback, format checks, and source-preservation checks guide revision, while persistent memory tracks asset lineage, editing history, and recoverable jobs.
    The agent delivers the selected video and an edit summary.
    Examples illustrate tool capabilities rather than a single execution trace.}
    \label{fig:method}
\end{figure*}

\paragraph{Overview.}
Given a source video, a natural-language instruction, and optional visual references, VE-Coder produces an edited video that realizes the requested changes while respecting specified preservation and delivery requirements.
Figure~\ref{fig:method} presents the framework.
A general-purpose coding agent coordinates five groups of MCP tools for generation, media processing, memory, visual analysis, and validation, alongside its native code and terminal capabilities.
The agent uses source observations and editing history to choose an action, inspects the resulting asset or tool feedback, and revises its decisions as needed.
The three components below provide execution, state, and assessment capabilities that the agent can interleave according to the task.
Our implementation exposes each tool group through a separate MCP service and a shared workspace.
\subsection{Grounded Edit Execution}
\label{sec:grounded-execution}

\paragraph{Source observations and editing requirements.}
The agent begins by interpreting the instruction in the context of the source video and its delivery constraints.
Imported videos receive asset identifiers and metadata describing their streams, dimensions, frame rate, and duration.
To inspect visual content, the media tools sample timestamped frames at evenly spaced positions, supporting 1--16 frames per call with a default of six.
These observations help the agent identify the target content and formulate task-specific operations.
The same interface can inspect intermediate assets, allowing subsequent decisions to use the content produced.

\paragraph{Combining generation and code.}
The action space includes generative editing, media operations, and agent-authored programs.
The generation interface submits a prompt with optional image or video references to a video generation model through an external adapter.
The harness records the returned task identifier and provides polling tools to retrieve the generated video as a managed asset.
Media tools expose trimming, resizing, muting, and FFmpeg filter operations.
For task-specific transformations, the agent can write and execute programs using available CV libraries, then import the output with links to its source assets.
These capabilities support the strategies illustrated in Figure~\ref{fig:spatialscout-teaser}(a), including code-only edits, programmatic refinement of generated footage, and compositing of source and generated content.
The agent can select among these strategies as observations and execution feedback accumulate.

\subsection{Persistent Editing State}
\label{sec:editing-state}

\paragraph{Asset versions and retrievable context.}
Successive edits can change the content and timing on which later operations depend.
VE-Coder maintains a persistent workspace to make those changes traceable.
Each registered asset stores its identifier, path, metadata, operation information, and parent asset identifiers.
Built-in edits create new assets linked to their inputs, and custom outputs can be registered with multiple parents to describe compositing operations.
This lineage lets the agent inspect an intermediate result together with its recorded origin when planning further changes.
The memory service stores notes, assets, jobs, run records, and visual-analysis reports in SQLite, with media files and reports held in the workspace.
Records are retrievable by type and text query, allowing the agent to recover relevant observations and task context across editing steps and sessions.
\begin{table*}[t]
\centering
\small
\caption{Video editing results on CoVEBench and IVEBench. Rows with harness ``None'' use direct model invocation. VE-Coder uses Codex (GPT-6.1-Sol) or Claude Code (Claude-Sonnet-5.5) with the listed generative backend. Avg. is the arithmetic mean of the four metrics. Dashes denote unreported results, and bold indicates the best reported value in each column.}
\label{tab:main_results}
\resizebox{0.95\textwidth}{!}{%
\begin{tabular}{@{}lccccccccccc@{}}
\toprule
\multirow{2}{*}{\textbf{Model}} & \multirow{2}{*}{\textbf{Harness}} & \multicolumn{5}{c}{\textbf{CoVEBench}} & \multicolumn{5}{c}{\textbf{IVEBench}} \\
\cmidrule(lr){3-7}\cmidrule(l){8-12}
& & UAS & IFS & SEM & DOVER & Avg. & UAS & IFS & SEM & DOVER & Avg. \\
\midrule

Wan-2.7 & None & 47.34 & 76.14 & 70.53 & -- & -- & -- & -- & -- & -- & -- \\
Wan-3.0 & None & 55.25 & 78.99 & 80.69 & 17.41 & 58.09 & 81.04 & 81.64 & 82.18 & \textbf{16.43} & 65.32 \\
Kiwi & None & 15.75 & 38.30 & 59.94 & -- & -- & -- & -- & -- & -- & -- \\
HappyHorse & None & 41.86 & 72.44 & 70.43 & -- & -- & -- & -- & -- & -- & -- \\
Seedance 2.0  & None     & 34.75 & 63.04 & 84.94 & \textbf{17.58} & 50.08 & 65.27 & 66.08 & 82.30 & 15.99 & 57.41 \\
Seedance 2.5  & None     & 39.73 & 67.58 & 86.77 & 16.29           & 52.59 & 72.65 & 73.19 & 84.68 & 15.36           & 61.47 \\
\midrule
\multicolumn{12}{c}{\textit{Codex + GPT-6.1-Sol}} \\
\midrule
Seedance 2.0 & VE-Coder & 76.88 & 89.57 & 84.74 & 14.45 & 66.41 & 93.27 & 93.32 & \textbf{86.97} & 15.06 & 72.15 \\
Seedance 2.5 & VE-Coder & \textbf{77.09} & \textbf{90.72} & \textbf{88.16} & 15.07 & \textbf{67.76} & \textbf{95.29} & \textbf{95.29} & 85.81 & 14.48 & \textbf{72.72} \\
\midrule
\multicolumn{12}{c}{\textit{Claude Code + Claude-Sonnet-5.5}} \\
\midrule
Seedance 2.0 & VE-Coder & 51.00 & 75.34 & 81.28 & 16.48 & 56.03 & 74.82 & 76.15 & 84.86 & 15.40 & 62.81 \\
Seedance 2.5 & VE-Coder & 40.78 & 69.27 & 87.47 & 16.08 & 53.40 & 81.08 & 81.78 & 85.42 & 14.99 & 65.82 \\

\bottomrule
\end{tabular}
}
\end{table*}
\paragraph{Durable generation jobs.}
Generation requests use persistent job records to support long-running operations and recovery.
The controller is instructed to supply a stable request key for each intended generation.
With this key, the harness atomically reserves a job and its request signature before contacting the provider.
Repeated calls with the same key and parameters return the existing record, while conflicting parameters are rejected.
After submission, the provider task identifier supports subsequent polling and result retrieval.
If the submission outcome is uncertain, the reserved record remains pending and can be associated with an existing provider task identifier through a recovery tool.
Completed outputs are downloaded and registered as assets, linking the generation job to the resulting media.

\subsection{Complementary Output Assessment}
\label{sec:output-assessment}

\paragraph{Visual feedback.}
The analysis service examines whether sampled frames exhibit the requested change and identifies visible quality issues.
In the Codex implementation, a separate read-only analysis process receives timestamped frames and an inspection question.
It is prompted to report observations, issues, and actionable editing suggestions, with conclusions scoped to the supplied frames.
The report is saved with the asset identifier, question, and sampled-frame information, making the assessment available to subsequent decisions.
This provides visual feedback on edited content alongside the deterministic checks below.

\paragraph{Delivery and content-preservation checks.}
The validation service inspects the encoded video against explicitly supplied requirements for dimensions, frame rate, and frame count.
For designated protected intervals, it also compares decoded source and candidate frames at their native dimensions.
Let $X_t$ and $Y_{\phi(t)}$ denote a source frame and its corresponding candidate frame, each of size $H\times W$ with $C$ color channels.
Their mean absolute error is
\begin{equation}
    e_t = \frac{1}{HWC}
    \left\|X_t-Y_{\phi(t)}\right\|_1,
    \label{eq:preservation-error}
\end{equation}
where the $\ell_1$ norm sums absolute differences over all pixel and channel entries.
For the compared frame indices $\mathcal{T}$, acceptance requires $\max_{t\in\mathcal{T}} e_t\leq\tau$, where $\tau$ is the specified tolerance, together with compatible frame dimensions and rates and complete coverage of each requested interval.
The comparison uses the full decoded frames and reports both mean and maximum frame error.

For protected intervals on an unchanged timeline, $\phi(t)=t$, and the validator additionally requires matching total decoded frame counts.
For content shifted by timeline edits, the caller supplies a source start time, a candidate start time, and a duration for each matched segment.
These values determine corresponding frame offsets at the shared frame rate, allowing comparison when total video lengths differ.
This explicit correspondence supports checking preserved segments after insertions or other temporal rearrangements.

\paragraph{Revision and delivery.}
Visual reports, validation results, and execution errors inform the agent's next action.
It can revise a program, change a generation request, or select another asset for further inspection.
When it selects a final result, the export tool remuxes the asset into an MP4 file, and the agent returns the asset identifier, output path, and edit summary.

\section{Experiments}

\subsection{Evaluation setup}
We evaluate VE-Coder on CoVEBench~\cite{wu2026covebench} and IVEBench~\cite{ICLR2026_ddfe6bae}, reporting UAS, IFS, SEM, and DOVER (which are derived from the original CoVEBench's evaluation).
Our main comparisons pair each Seedance backend with direct invocation and with VE-Coder, allowing us to assess the gains from the harness for a given generative model.
We consider Seedance 2.0 Fast (abbreviated as Seedance 2.0) and Seedance 2.5, with either Codex (GPT-6.1-Sol) or Claude Code (Claude-Sonnet-5.5) as the coding agent. Language models are under the `high` reasoning effort. For Wan-2.7, Kiwi, and HappyHorse, we directly refer to the result from CoVEBench without running the inference stage.

\subsection{Main Results}

Table~\ref{tab:main_results} shows that VE-Coder improves the average score across both benchmarks, both Seedance backends, and both coding agents.
With Codex, the gains on CoVEBench are 16.33 points for Seedance 2.0 and 15.17 points for Seedance 2.5, yielding average scores of 66.41 and 67.76, respectively.
The corresponding gains on IVEBench are 14.74 and 11.25 points, yielding scores of 72.15 and 72.72.
Codex with Seedance 2.5 achieves the highest reported average on both benchmarks, surpassing Wan-3.0 by 9.67 and 7.40 points, respectively.
The gains across these configurations support the effectiveness of combining generative editing with the coding-agent harness. Because DOVER estimates the general fluency and quality of the video, and VE-Coder sometimes applies code-only edits, the DOVER score of VE-Coder lacks behand directly using the corresponding video generation model.

\begin{figure*}[t]
    \centering
    \includegraphics[width=1\linewidth]{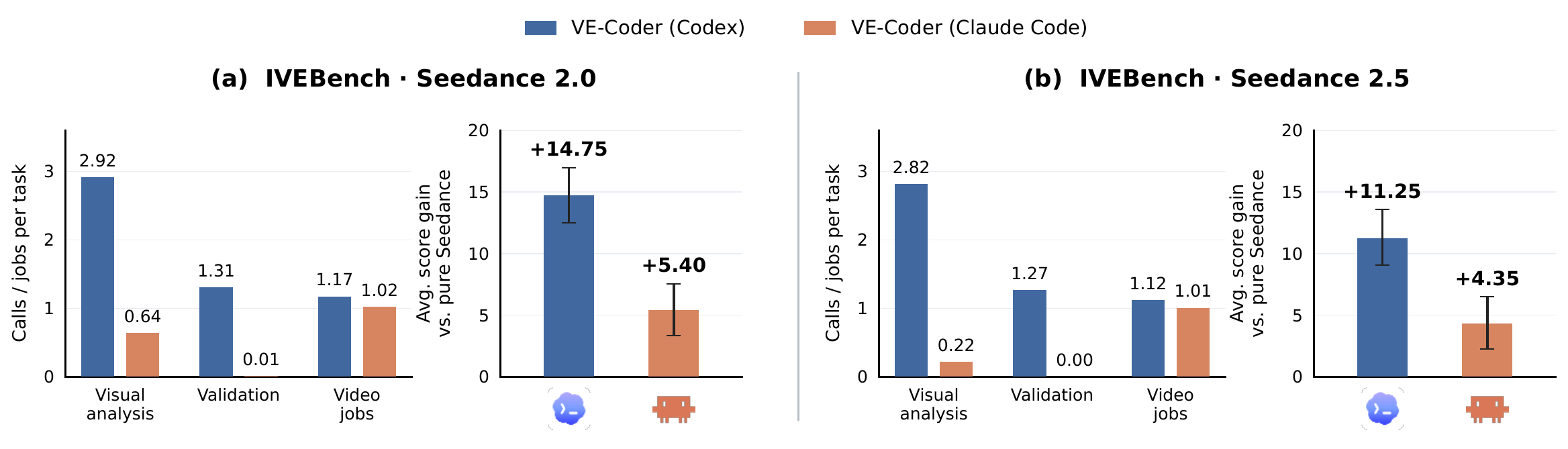}
    \caption{Tool use and average score gains of VE-Coder on IVEBench with Codex and Claude Code. Panels (a) and (b) use Seedance 2.0 Fast and Seedance 2.5, respectively. Tool counts are reported per task, and score gains are relative to direct invocation of the corresponding Seedance backend.}
    \label{fig:tool-usage}
\end{figure*}

\paragraph{Effect of the coding agent.}
The magnitude of the gain also depends on the coding agent (Table~\ref{tab:main_results}).
Claude Code improves over direct invocation by 0.81--5.95 points across the four settings.
Under the same generative backend, Codex exceeds Claude Code by 10.38--14.36 points on CoVEBench and 6.90--9.34 points on IVEBench.
Backend rankings also vary with the agent on CoVEBench, where Codex performs better with Seedance 2.5 and Claude Code performs better with Seedance 2.0.
The tool-use analysis in Figure~\ref{fig:tool-usage} further characterizes the differences between the two agents.
\begin{figure}[t]

\centering
    \includegraphics[width=1\linewidth]{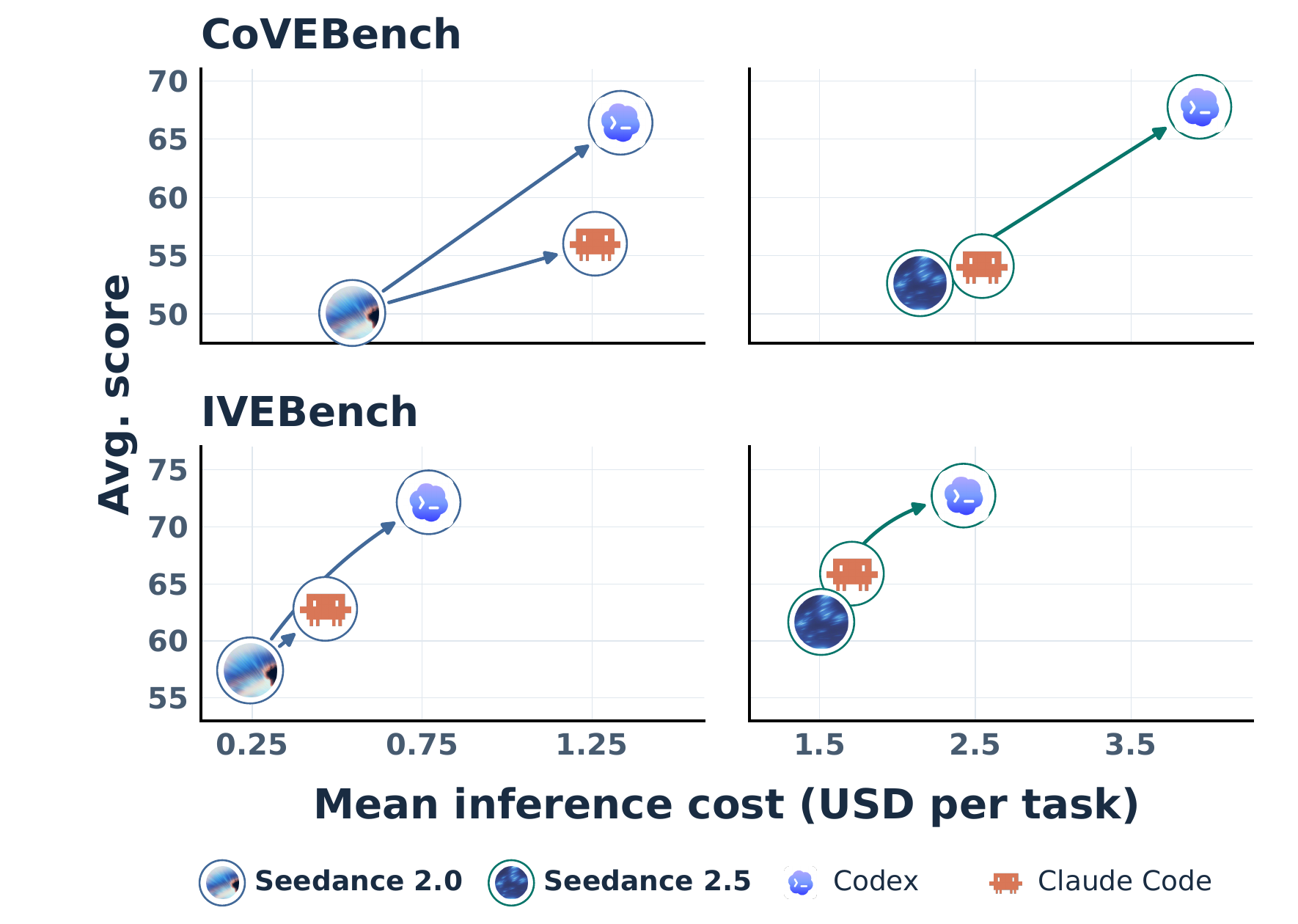}
    \caption{Mean inference cost per task and average editing score on CoVEBench and IVEBench. Arrows connect direct Seedance invocation to VE-Coder using the same generative backend.}
    \label{fig:inference-cost}
\end{figure}
\paragraph{Inference cost.}
Figure~\ref{fig:inference-cost} shows the inference cost associated with the score improvements.
For each benchmark and backend, VE-Coder increases both mean cost per task and average score over direct invocation, with Codex achieving higher scores at greater cost than Claude Code.
The choice of generative backend introduces a further trade-off.
With Codex, moving from Seedance 2.0 to 2.5 raises the average by 1.35 points on CoVEBench and 0.57 points on IVEBench (Table~\ref{tab:main_results}), alongside a marked increase in cost.
Seedance 2.0 consequently offers a less expensive configuration with a small reduction in average score.
\subsection{Ablation Studies}

Table~\ref{tab:ve-coder-ablation} examines MCP support and generative editing on CoVEBench by removing MCP, Seedance 2.0 Fast, or both from VE-Coder.
We measure each change relative to the full configuration reported in this table.

\begin{table}[t]
  \centering
  \caption{Ablations on CoVEBench. Seedance denotes Seedance 2.0 Fast. Each variant removes the indicated component or components from the full VE-Coder configuration.}
  \label{tab:ve-coder-ablation}
  
  \resizebox{\columnwidth}{!}{%
    \begin{tabular}{@{}lccccc@{}}
      \toprule
      \textbf{Method} & \textbf{UAS}  & \textbf{IFS}  & \textbf{SEM} 
        & \textbf{DOVER}  & \textbf{Avg.}  \\
      \midrule
      VE-Coder & \textbf{76.88} & \textbf{89.57} & 84.74 & 14.45 & \textbf{66.41} \\
      \quad \textit{w/o MCP }& 73.26 & 89.17 & 84.30 & 14.35 & 65.27 \\
      \quad \textit{w/o Seedance} & 65.84 & 83.74 & 87.27 & \textbf{15.35} & 63.05 \\
      \quad \textit{w/o MCP and Seedance} & 67.30 & 85.25 & \textbf{88.23} & 15.07 & 63.96 \\
      \bottomrule
    \end{tabular}%
  }
\end{table}

\paragraph{Removing MCP tools.}
With Seedance available, removing MCP lowers the average score from 66.61 to 65.27 (Table~\ref{tab:ve-coder-ablation}). This suggests coding agents can not be generalized to video fields because its tools are mainly developed for conding, rather than video settings.

\paragraph{Removing the generative backend.}
Removing the video generation model produces the largest average-score decrease in Table~\ref{tab:ve-coder-ablation}, from 66.61 to 63.05.
UAS and IFS fall by 11.49 and 6.46 points, respectively, highlighting the contribution of generative editing to these metrics. This suggests that although coding agents can edit videos directly, a video generation model is still indispensable for dedicated visual and audio effects.

\section{Analysis}

\begin{figure}[t]
\centering
    \includegraphics[width=1\linewidth]{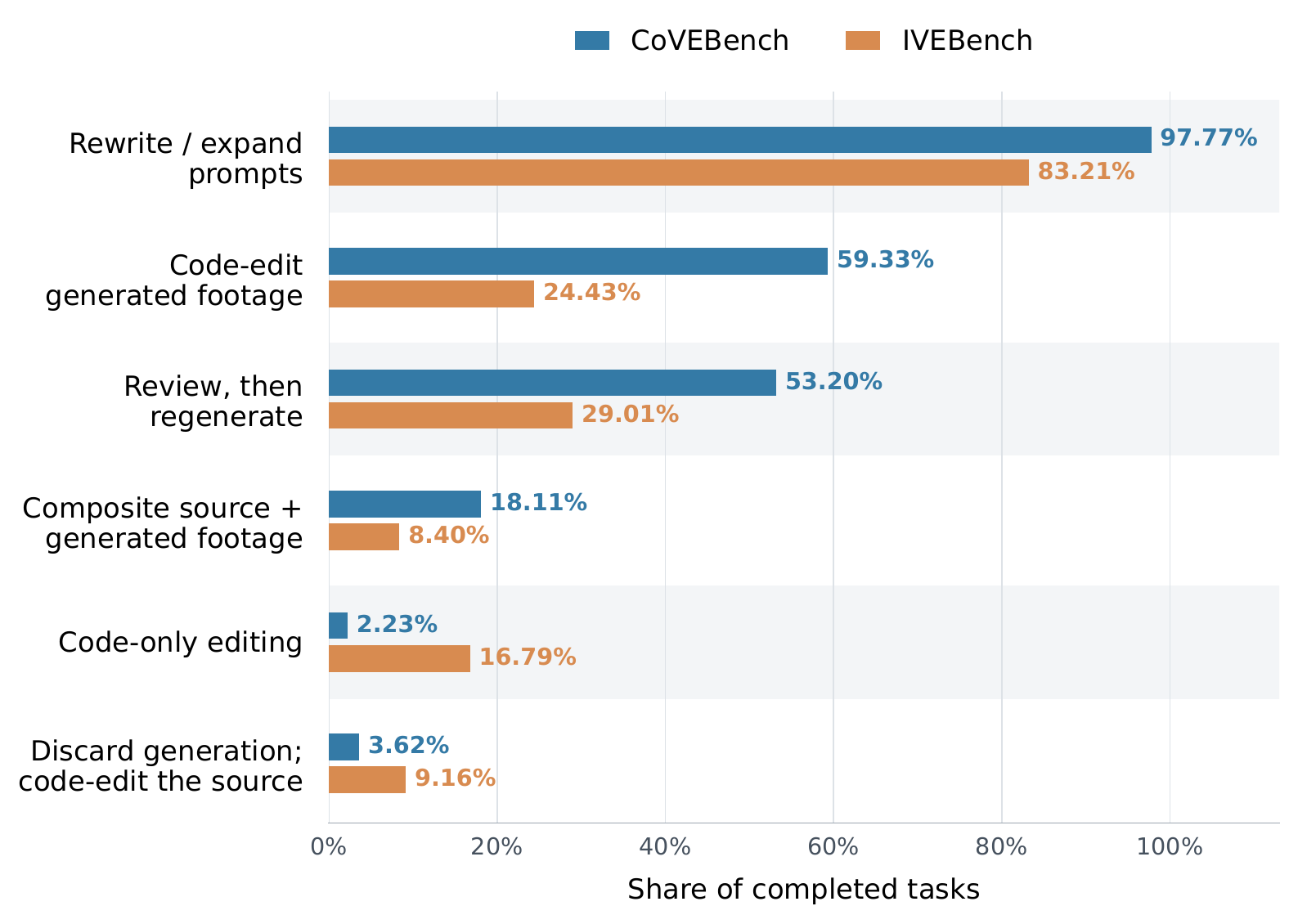}
    \caption{Observed editing behaviors of VE-Coder using Codex (GPT-6.1-Sol) and Seedance 2.5. Bars report the share of completed tasks exhibiting each behavior. A task can exhibit multiple behaviors, and possible behaviors are not all listed in the figure.}
    \label{fig:behavior-analysis}
\end{figure}

\subsection{Tool-use Patterns}
The agent comparison in Figure~\ref{fig:tool-usage} reveals a pronounced difference in output assessment on IVEBench.
With Seedance 2.0 (Figure~\ref{fig:tool-usage}~(a)), Codex averages 2.92 visual-analysis calls and 1.31 validation calls per task, compared with 0.64 and 0.01 for Claude Code.
The same pattern holds with Seedance 2.5 (Figure~\ref{fig:tool-usage}~(b)), with counts of 2.82 and 1.27 for Codex and 0.22 and 0.00 for Claude Code.
Generation-job counts are closer, ranging from 1.12--1.17 for Codex and 1.01--1.02 for Claude Code across the two backends.
Together with the score differences in Table~\ref{tab:main_results}, these observations associate Codex's stronger results with more frequent use of visual analysis and validation. Claude code, on the other hand, uses fewer visual tools, and its agentic capability is not fully discovered. Claude code mainly rewrites the instruction, and prompt the generation model to directly generate the final video. This explains why the score on claude code is very similar with using the original video generation model.
\begin{figure*}[t]
    \centering
    \includegraphics[width=1\linewidth]{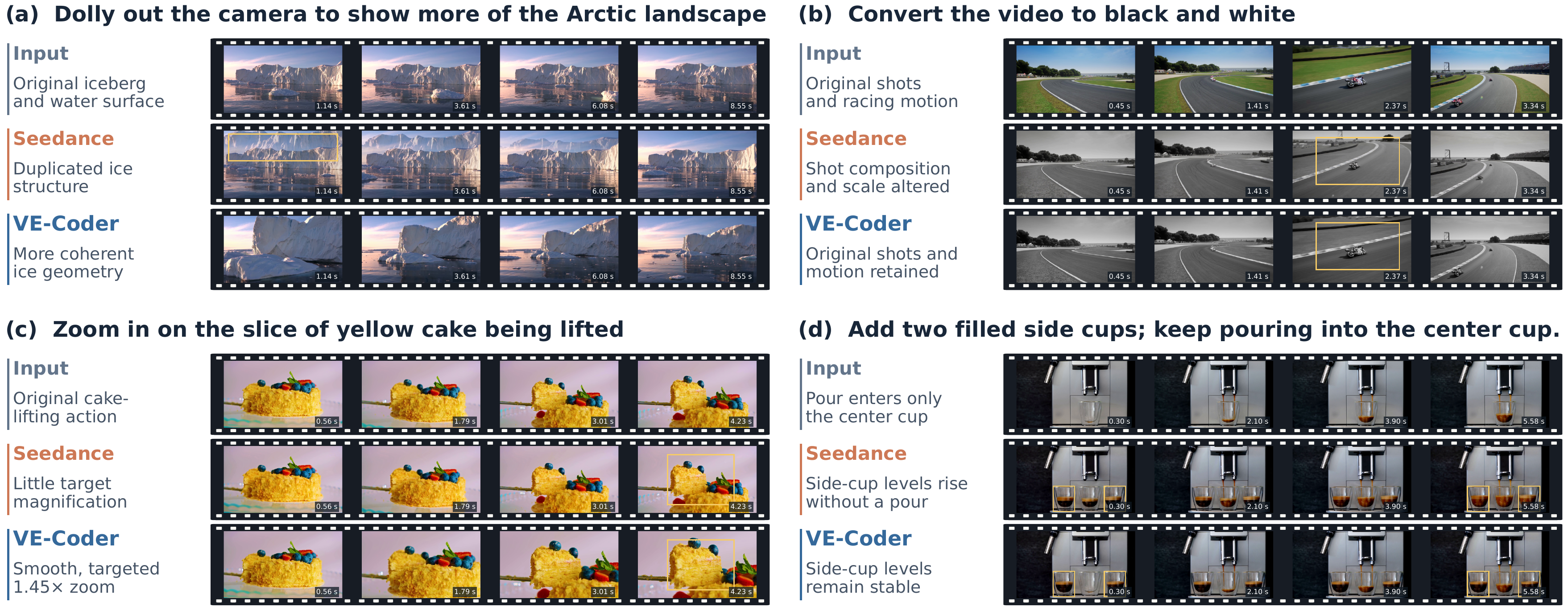}
    \caption{Qualitative comparisons of direct Seedance invocation and VE-Coder. Each example shows sampled frames from the input and both outputs. Panels show (a) camera pullback, (b) black-and-white conversion, (c) targeted zoom, and (d) addition of filled side cups while pouring continues into the center cup.}
    \label{fig:case-study-film}
\end{figure*}

\begin{figure*}[t]
    \centering
    \includegraphics[width=1\linewidth]{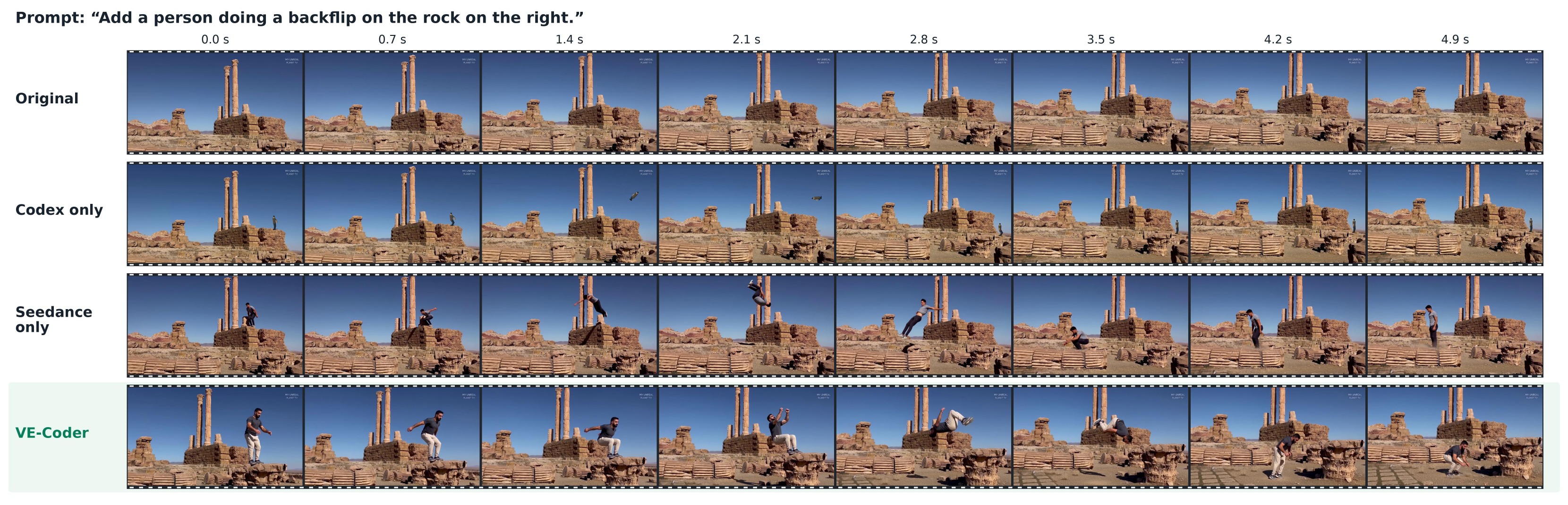}
    \caption{The agent is prompted to add a person performing a backflip on the rock to the right. However, Codex produces temporally inconsistent motion, while Seedance misinterprets the requested backflip as a frontflip.}
    \label{fig:case-study-detail}
\end{figure*}
\subsection{Editing Strategies}
Because VE-Coder is an end-to-end agentic system, the coding agent can automatically develop multiple editing strategies, with no human instructions or pre-defined workflows. As presented in Figure~\ref{fig:behavior-analysis}, more than 80\% trajectories contain rewriting the user prompt to cover more details. The advantage of coding agents are also presented (see `Code-edit generated footage` and `Code-only editing`), where the coding agent applies frame-wise edits with code to cover the details. One interesting finding is that the coding agent can generate a new video, and use code to combine the source and gerated video. This strategy is extremely important in video editing, because it can perfectly preserve the information in the original video. For instance, if the user prompts to change the background, the coding agent can generate a new background video, and segment the frontground scenes from the source video, and paste it in front of the new background.

In brief, VE-Coder’s fully automated agentic design enables it to employ a broad range of editing strategies. Figure~\ref{fig:behavior-analysis} presents only a subset of the strategies we identified and manually categorized; the agent may use additional strategies that are not captured in this analysis. This open-ended strategy space is a key advantage of agentic systems.

\subsection{Case Study}
Figure~\ref{fig:case-study-film} illustrates how the requested changes interact with scene structure and content preservation.
In panel~(a), VE-Coder produces more coherent ice geometry during the camera pullback, compared with the duplicated structure visible in the Seedance output.
In panel~(b), the black-and-white conversion preserves the source shot composition and vehicle scale more closely.
Panel~(c) demonstrates targeted camera control, with a $1.45\times$ zoom on the lifted cake slice.
Finally, panel~(d) shows stable liquid levels in the added side cups across the sampled frames as pouring continues into the center cup.
These examples complement the quantitative results by illustrating spatially targeted edits and preservation of content outside the requested changes.

We present a more detailed case study in Figure~\ref{fig:case-study-detail}. The original video contains no human characters, and the instruction is to add a person performing a backflip on the rock to the right. Codex attempts to fulfill this request by overlaying computer-generated graphics onto the video. However, the resulting character lacks realism, and its motion, which is explicitly scripted in code, appears temporally inconsistent. In contrast, Seedance 2.0 generates more fluent motion but fails to follow the instruction accurately. As illustrated in the third row of Figure~\ref{fig:case-study-detail}, the person performs a frontflip rather than the requested backflip. This example highlights a limitation of video generation models in accurately following fine-grained motion instructions. VE-Coder, on the other hand, successfully generates a realistic person performing a fluent backflip, demonstrating its ability to combine motion quality with more accurate instruction following.

\subsection{Cost-performance Tradeoff}

As shown in Figure~\ref{fig:inference-cost}, VE-Coder improves editing performance at the expense of additional inference costs, primarily from two sources: (1) the token consumption of the coding agent and (2) repeated video generation during iterative refinement.
\begin{table}[t]
\centering
\caption{Editing scores and averaged cost with the Codex backend.}
\label{tab:video-editing-scores-cost}
\resizebox{0.48\textwidth}{!}{%
\begin{tabular}{l|r|rrr}
\toprule
\textbf{Model} & \textbf{Mean} & \textbf{Cost} & \textbf{LLM Cost} & \textbf{Video Cost} \\
\midrule
GPT-6.1 Sol   & \textbf{66.41} & \$0.67 & \$0.41       & \$0.25 \\
GPT-6.1 Terra & 62.21          & \$1.17 & \$0.24       & \$0.93 \\
DS V4.1 Flash & 65.46          & \$0.47 & \$0.15 & \$0.32 \\
\bottomrule
\end{tabular}%

}
\end{table}
A natural approach to reducing inference costs is to replace expensive LLMs, such as those in the GPT and Claude families, with more affordable alternatives. We evaluate DeepSeek-V4.1-Flash and GPT-6-Terra, with results reported in Table~\ref{tab:video-editing-scores-cost}. Surprisingly, switching to cheaper LLMs does not necessarily reduce the overall inference cost. This is because weaker models tend to invoke video generation models more frequently, increasing the number of generation iterations. Given that video generation is substantially more expensive than LLM inference, the savings from cheaper LLM tokens can easily be outweighed by the additional generation costs. As presented in Table~\ref{tab:video-editing-scores-cost}, switching GPT-6.1-Sol to GPT-6.1-Terra or Deepseek-V4.1-Flash reduces the LLM cost, but the video cost increases dramatically, thus the overall cost increases rather than decreases.

These findings suggest a different cost-optimization strategy: rather than reducing the cost of the reasoning model, it may be more effective to use stronger LLMs to coordinate cheaper video generation models, thereby reducing unnecessary generation attempts while maintaining editing quality. Figure~\ref{fig:inference-cost} provides supporting evidence for this strategy. Specifically, compared with Seedance 2.5, Seedance 2.0 Fast achieves both lower inference costs and better performance when integrated into VE-Coder, across both CoVEBench and IVEBench. This result highlights the importance of optimizing the overall agent-model system rather than minimizing the cost of individual components.
\section{Related Work}

\paragraph{Controllable Video Editing.}
Early diffusion-based methods use attention fusion, feature propagation, and flow-guided attention to preserve source structure and temporal coherence in text-guided editing~\cite{qi2023fatezero,geyer2024tokenflow,cong2024flatten}.
Recent unified frameworks support multimodal conditions, including reference images, audio, and spatial masks~\cite{jiang2025vace,minimaxh3,ICLR2026_2e37e565, wen2026ave}.
Models such as Bernini further incorporate multimodal language models to interpret editing intent and guide synthesis~\cite{wei2026univideo,cong2026viva,team2026bernini}.
Despite these advances, complex editing instructions in real-world scenarios remain challenging~\cite{wu2026covebench}.
Our coding agent addresses this challenge by combining generative tools with task-specific code and iteratively refining outputs to meet user requirements.

\paragraph{Agents for Video Editing.}
Video editing agents combine language models for planning, tools for execution, and feedback for refinement.
Planning translates user intent into editing actions, structured conditions, or hierarchical plans~\cite{wang2024lave,yu2026aurora,li2026direct}.
Execution frameworks coordinate specialized agents and editing tools to implement these plans~\cite{zhou2026videoagent,yan2026crayotter}.
Feedback supports iterative refinement through editor--critic collaboration and result evaluation~\cite{sandoval2025editduet}.
However, relying solely on predefined editing operations can limit flexibility in addressing complex user requirements.
Our framework places coding capabilities at the core of video editing, enabling the agent to write, execute, and revise task-specific code in combination with generative operations.

\paragraph{Coding Agents and Harnesses.}
Coding agents represent actions as executable programs, enabling flexible tool composition and task-specific processing~\cite{liang2023code,wang2024executable}. Systems such as SWE-agent, Codex, and Claude Code integrate file editing, command execution, and feedback, allowing agents to inspect results and iteratively refine their implementations~\cite{yang2024sweagentagentcomputerinterfacesenable,openaiCodex,anthropicClaudeCode}. Supporting harnesses and platforms provide context management, persistent state, and extensible tool interfaces for sustained interaction with execution environments~\cite{wang2025openhands,anthropicHarness,deepseek-harness2026,zhang2025one}. Coding agents have emerged as a successful approach to complex software engineering tasks~\cite{jimenez2023swe,zhang2026repozero}. Their core capabilities—including planning, memory, and self-verification—also have potential applications beyond software engineering, including video editing. Building on these capabilities, VE-Coder equips a general-purpose coding agent with generative tools, persistent editing state, and complementary output-assessment mechanisms to support adaptive video editing.

\section{Conclusion}

We presented VE-Coder, a video editing harness that enables a general-purpose coding agent to combine generative tools with task-specific programs.
Grounded edit execution, persistent editing state, and complementary output assessment support iterative editing informed by source observations, asset histories, and inspection feedback.
Experiments on CoVEBench and IVEBench show improvements over direct Seedance invocation across two generative backends and two coding agents.
Component ablations favor the full configuration on these metrics and the average score, while behavior analysis illustrates how agents combine generation, code, and review across tasks.
The results also reveal trade-offs in inference cost and DOVER scores, together with differences in how coding agents use the available tools.
These findings motivate more efficient assessment and refinement strategies that improve instruction fulfillment while preserving video quality.

 \paragraph{Future Work}
With the rapid advancement of large language models, LLM-based agents are increasingly being applied to domains beyond traditional language-centric tasks. This work exemplifies an emerging trend in which agentic methodologies demonstrate considerable potential in tackling problems from fields previously considered unrelated to language modeling. We hope this study will encourage further exploration of the applicability of LLM-based agents across diverse research domains and inspire the discovery of new opportunities for agentic approaches.

\clearpage
\balance
\bibliographystyle{icml2026}
\bibliography{example_paper}


\end{document}